\documentclass[10pt,twocolumn,letterpaper]{article}

\PassOptionsToPackage{table}{xcolor}

\usepackage[pagenumbers]{cvpr} 

\usepackage{tcolorbox}
\tcbuselibrary{breakable}

\definecolor{RouterBack}{HTML}{EFF4FC}
\definecolor{RouterTitle}{HTML}{D9E6F8}
\definecolor{RouterFrame}{HTML}{9DB8E6}
\definecolor{RouterText}{HTML}{2A4F8F}
\definecolor{ConsolidatorBack}{HTML}{FEF8EC}
\definecolor{ConsolidatorTitle}{HTML}{FBE9C4}
\definecolor{ConsolidatorFrame}{HTML}{E8C77F}
\definecolor{ConsolidatorText}{HTML}{7A5310}
\definecolor{AnswererBack}{HTML}{FCF3FC}
\definecolor{AnswererTitle}{HTML}{F3DDF5}
\definecolor{AnswererFrame}{HTML}{D9A6E0}
\definecolor{AnswererText}{HTML}{7A2E87}
\definecolor{JudgeBack}{HTML}{F5F6F8}
\definecolor{JudgeTitle}{HTML}{E3E6EB}
\definecolor{JudgeFrame}{HTML}{B5BCC7}
\definecolor{JudgeText}{HTML}{3D4654}

\tcbset{
  promptbase/.style={
    breakable,
    fonttitle=\bfseries\small,
    fontupper=\footnotesize\raggedright,
    boxrule=0.6pt, arc=2pt,
    left=4pt, right=4pt, top=3pt, bottom=3pt,
    toptitle=1pt, bottomtitle=1pt,
    before skip=6pt, after skip=8pt},
  promptcolor/.style={
    colback=#1Back, colbacktitle=#1Title,
    colframe=#1Frame, coltitle=#1Text},
}
\newtcolorbox{ttcolorbox}[2][Judge]{promptbase, promptcolor=#1, title={#2}}

\definecolor{cvprblue}{rgb}{0.21,0.49,0.74}
\usepackage[pagebackref,breaklinks,colorlinks,allcolors=cvprblue]{hyperref}

\usepackage[table]{xcolor}

\usepackage{pgfplots}
\usepgfplotslibrary{groupplots}
\pgfplotsset{compat=1.18}

\definecolor{QwenBlue}{HTML}{456B85}
\definecolor{QwenLight}{HTML}{EAF3F9}

\definecolor{GPTPurple}{HTML}{5C7467}
\definecolor{GPTLight}{HTML}{EDF4EF}

\definecolor{OursYellow}{HTML}{FAF2E5}

\def\confName{CVPR}
\def\confYear{2027}

\title{EviLoom: Query-Time Evidence Weaving from Multimodal Memory}

\author{
\textbf{Dannong Xu}$^{1,*}$,
\textbf{Xinjiang Wang}$^{2,\dagger}$,
\textbf{Jinglu Wang}$^{2}$,
\textbf{Zongyu Guo}$^{2}$,
\textbf{Yan Lu}$^{2}$\\[0.2em]
{\normalsize $^{1}$The Australian National University, $^{2}$Microsoft Research Asia}
}

\begin{document}

\twocolumn[{
\maketitle

\renewcommand\twocolumn[1][]{#1}%
{\captionsetup{type=figure}
\begin{center}
		\includegraphics[width=1.0\linewidth]{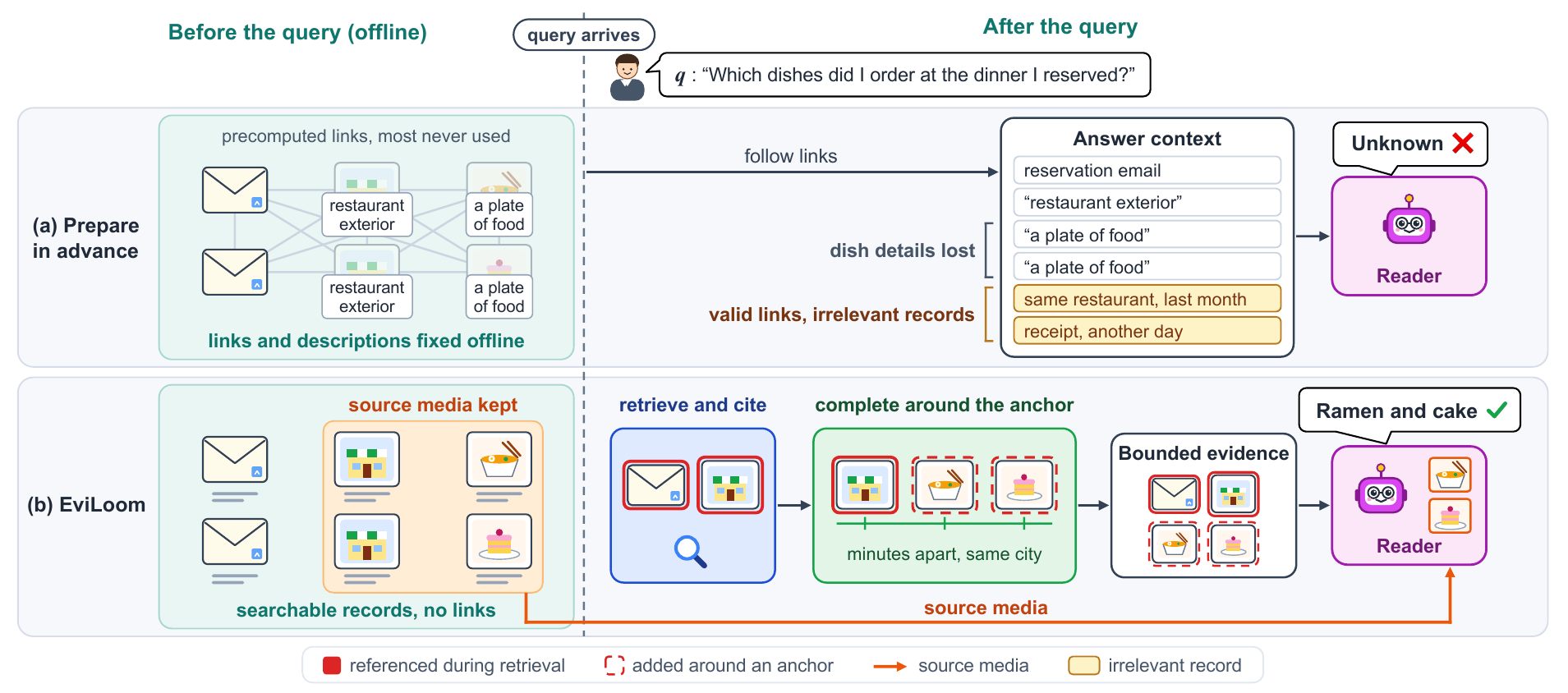}
	\end{center}
    \vspace{-0.5cm}
	\caption{\textbf{EviLoom decides which records to combine and which details to examine only after the query is known.} (a) Methods that prepare memory in advance fix links and descriptions offline. Following valid links brings irrelevant records into the answer context, and the descriptions omit the dishes, so the reader cannot answer. (b) EviLoom keeps searchable records and the source media without precomputed links. Once the query arrives, it cites the reservation email and the restaurant photo, adds the dish photos taken minutes later in the same city, and gives the reader a bounded evidence set together with its source media.}
	\label{teaser_figure}
}%
 \vspace{0.8cm}
}]

{\renewcommand{\thefootnote}{}%
\makeatletter\renewcommand{\@makefntext}[1]{\noindent#1}\makeatother
\begin{NoHyper}
\footnotetext{$^{*}$Work done during internship at Microsoft Research Asia.\newline $^{\dagger}$Project Lead.}
\end{NoHyper}}

\begin{abstract}
Multimodal memory systems must answer questions that arise long after their records are collected, without knowing in advance which records and details those questions will need. Existing methods prepare associations and descriptions offline, before any question is known. Following prepared relations can bring irrelevant records into the answer context, and compressed descriptions can omit visual details that a later question requires. We present \textbf{EviLoom}, a framework that decides which records to combine and which details to examine only after the question is known. Offline, EviLoom builds searchable records and keeps the source media, without precomputing relations. At query time, multi-round retrieval identifies the items that the reasoning depends on, and the images among them anchor a local completion step that adds records captured nearby in time and place. A consolidation step keeps these key items while fitting the evidence within a fixed budget, and the answerer reads the source media of this bounded evidence set directly. On ATM-Bench for personal long-term memory and MultiHaystack for general-domain multimodal retrieval, EviLoom achieves state-of-the-art results under both open-source and proprietary backbones. It improves the overall score on ATM-Bench by up to 3.8 percentage points while reducing online cost by at least $5.6\times$ relative to the strongest baselines. Code is available at \url{https://github.com/Danielxu0208/EviLoom}.

\end{abstract}
    
\section{Introduction}
\label{sec:intro}

Multimodal memory systems must support future questions, even though the records and details needed to answer them are not known at the time of collection. Systems such as OmniQuery~\citep{li2025omniquerycontextuallyaugmentingcaptured} illustrate the need to recover information distributed across visual records and their surrounding context. As memory histories expand, limited context windows and processing budgets make exhaustive inspection of all records impractical~\citep{chandrasegaran2024hourvideo1hourvideolanguageunderstanding}. A common strategy is therefore to organize reusable structures and content representations in advance. Zep~\citep{rasmussen2025zeptemporalknowledgegraph} builds temporal knowledge graphs, while $\text{EM}^2\text{Mem}$ ~\citep{chen2026em2memeventcentricmultimodalmemory} aligns multimodal observations around events and connects them through episodic and semantic graphs. Pensieve~\citep{jiang2025memoryqaansweringrecallquestions} prepares image descriptions by anticipating plausible recall questions. These approaches encode associations and emphasize selected aspects of experience before the specific queries they will support are known.

However, future queries may require combinations of records and levels of detail that are not anticipated during offline preparation. For example, a dinner may be documented in a reservation email, photographs of the restaurant, and images of the dishes. Determining its date and venue can draw on reservation and restaurant records, whereas identifying the dishes may require inspecting the associated photographs. Precomputing relations can incur construction and maintenance costs for associations that subsequent queries never use. Moreover, traversing a valid relation can retrieve records that are irrelevant to the current query~\citep{han2026ragvsgraphragsystematic,xiang2026usegraphsragcomprehensive}. If included in the answer context, these records consume limited context capacity and may distract the reader~\citep{shi2023largelanguagemodelseasily,liu2023lostmiddlelanguagemodels,yoran2024makingretrievalaugmentedlanguagemodels,Cuconasu_2024}. Compression introduces a complementary risk, as it may omit visual details that later become necessary~\citep{yeo2026worldmmdynamicmultimodalmemory}. A description sufficient to identify the dinner may omit dish identities, quantities, or visible text needed to answer a different query. Retaining the original media is useful only if the relevant content reaches the reader. Both risks reflect decisions about associations and content made before a query establishes which records should be combined and which details must be examined.

These limitations motivate a separation between searchable memory and the evidence assembled to answer a specific query~\citep{yan2025generalagenticmemorydeep,zhou2026justintimememorylearningcurate}. We introduce EviLoom, a framework that assembles evidence from multimodal memory once a query is known. During offline preparation, EviLoom constructs reusable retrieval representations while retaining access to the source content. At query time, images referenced during retrieval serve as anchors for discovering additional supporting records. EviLoom preserves key evidence within a bounded answer context and presents the source media of this context to the reader model for direct inspection. Because the context is bounded, this inspection remains affordable. This design allows the current query to guide both the assembly of supporting records and access to visual details that offline descriptions may omit.

We evaluate EviLoom on two benchmarks with contrasting settings: ATM-Bench~\citep{mei2026accordingmelongtermpersonalized}, which covers years of personal emails, images, and videos, and MultiHaystack~\citep{xu2026multihaystackbenchmarkingmultimodalretrieval}, a general-domain corpus whose distractors closely resemble the unique supporting item of each question. We compare it with memory systems, a graph-based retriever, and a retrieval baseline that passes source media to the reader, under both an open-source and a proprietary answering backbone. EviLoom achieves the best result on every metric of both benchmarks under both backbones, and improves the overall score on ATM-Bench over the strongest baseline by 3.8 and 3.6 percentage points with the open-source and proprietary backbones, respectively. The largest gains appear on list questions, which require all records of an event, and on MultiHaystack categories that depend on fine visual details. These correspond to the two decisions that EviLoom makes only after the query is known: which records should be combined and which details must be examined. EviLoom also attains this accuracy at the lowest online cost among all methods, $5.6\times$ to $8.0\times$ lower than that of the strongest baselines. On ATM-Bench-Hard, the challenging split of ATM-Bench whose questions require about four times as many evidence items, the margin over the strongest of these baselines grows to 9.7 points. EviLoom also achieves a higher overall score than a coding agent that inspects the memory store with shell commands, at $6.9\times$ lower cost.

Our contributions are as follows:

\begin{itemize}
\item We introduce EviLoom, a framework for query-time evidence assembly from multimodal memory. It separates reusable retrieval representations from the answer context and coordinates the organization of supporting records with access to selected source media.
\item We develop a local evidence completion mechanism driven by images referenced during query processing. It forms candidate associations on demand using city and timestamp metadata, then combines the preservation of key references, selection under a record budget, and direct reading of multimodal source content.
\item We compare EviLoom with existing methods on personal memory and general-domain benchmarks, where it achieves state-of-the-art results at the lowest online cost.
\end{itemize}
\section{Related Works}
\label{sec:relatedwork}

\paragraph{Long Term Multimodal Memory.}
Long term multimodal memory supports recall across accumulated interactions and perceptual histories~\citep{wang2025mirixmultiagentmemoryllmbased,feng2026m2amultimodalmemoryagent,long2025seeinglisteningrememberingreasoning,park2023generativeagentsinteractivesimulacra,zhong2023memorybankenhancinglargelanguage,he2024malmmmemoryaugmentedlargemultimodal,wang2024lifelongmemoryleveragingllmsanswering,hu2026evermemosselforganizingmemoryoperating}. Answering questions over these histories requires combining evidence across records and accessing specific visual details~\citep{mei2026accordingmelongtermpersonalized,chai2026smmbenchbenchmarksourcedistributedmultimodal,guo2026memeyevisualcentricevaluationframework,hu2026evaluatinglonghorizonmemorymultiparty,maharana2024evaluatinglongtermconversationalmemory,wu2025longmemevalbenchmarkingchatassistants}. EviLoom focuses on assembling such evidence into a bounded answering context.

\paragraph{Memory Representation and Organization.}
Memory systems prepare reusable relations between records~\citep{rasmussen2025zeptemporalknowledgegraph,chen2026em2memeventcentricmultimodalmemory,yang2025wikiautogenmultimodalwikipediastylearticle,edge2025localglobalgraphrag,gutiérrez2025ragmemorynonparametriccontinual} or compact representations through fact extraction and summarization~\citep{chhikara2025mem0buildingproductionreadyai,fang2026lightmemlightweightefficientmemoryaugmented,liu2026simplememefficientlifelongmemory,sarthi2024raptorrecursiveabstractiveprocessing,rezazadeh2025isolatedconversationshierarchicalschemas}. Preparation can also include access programs compiled for anticipated questions~\citep{sun2026pmmcprospectivemultimodalmemory}. These designs remain compatible with retrieval conditioned on the current query and access to source records~\citep{gutiérrez2025ragmemorynonparametriccontinual,yu2025visragvisionbasedretrievalaugmentedgeneration,faysse2025colpaliefficientdocumentretrieval,chen2024documenthaystacksvisionlanguagereasoning}. EviLoom prepares searchable representations and retains source mappings, while deferring local evidence expansion and consolidation to the actual question. Its evidence assembly does not require a persistent relation graph or predicted query programs.

\paragraph{Evidence Construction at Query Time.}
Query dependent memory systems curate retained histories and revisit sources to construct task specific contexts~\citep{packer2024memgptllmsoperatingsystems,lee2024humaninspiredreadingagentgist,yan2025generalagenticmemorydeep,zhou2026justintimememorylearningcurate}. Related methods recover supporting context around source anchors or evidence gaps~\citep{wang2026cuememcueguidedcontextreconstruction,li2026evimemevidencegapdriveniterativeretrieval,asai2023selfraglearningretrievegenerate,qian2025memoragboostinglongcontext}, and adapt access to visual content according to current information needs~\citep{yeo2026worldmmdynamicmultimodalmemory,liu2026omnisimplememautoresearchguideddiscoverylifelong,huang2026m3exambenchmarkingmultimodalmemory}. EviLoom builds on these principles by coupling reference-driven expansion with retention of key referenced records. Candidate images explicitly referenced during query processing trigger local expansion, and consolidation protects key referenced records under a record budget. Selected source media accompany retained records during answering.
\section{EviLoom}
\label{sec:eviloom}

\begin{figure*}[t!]
	\begin{center}
        \includegraphics[width=1.0\linewidth]{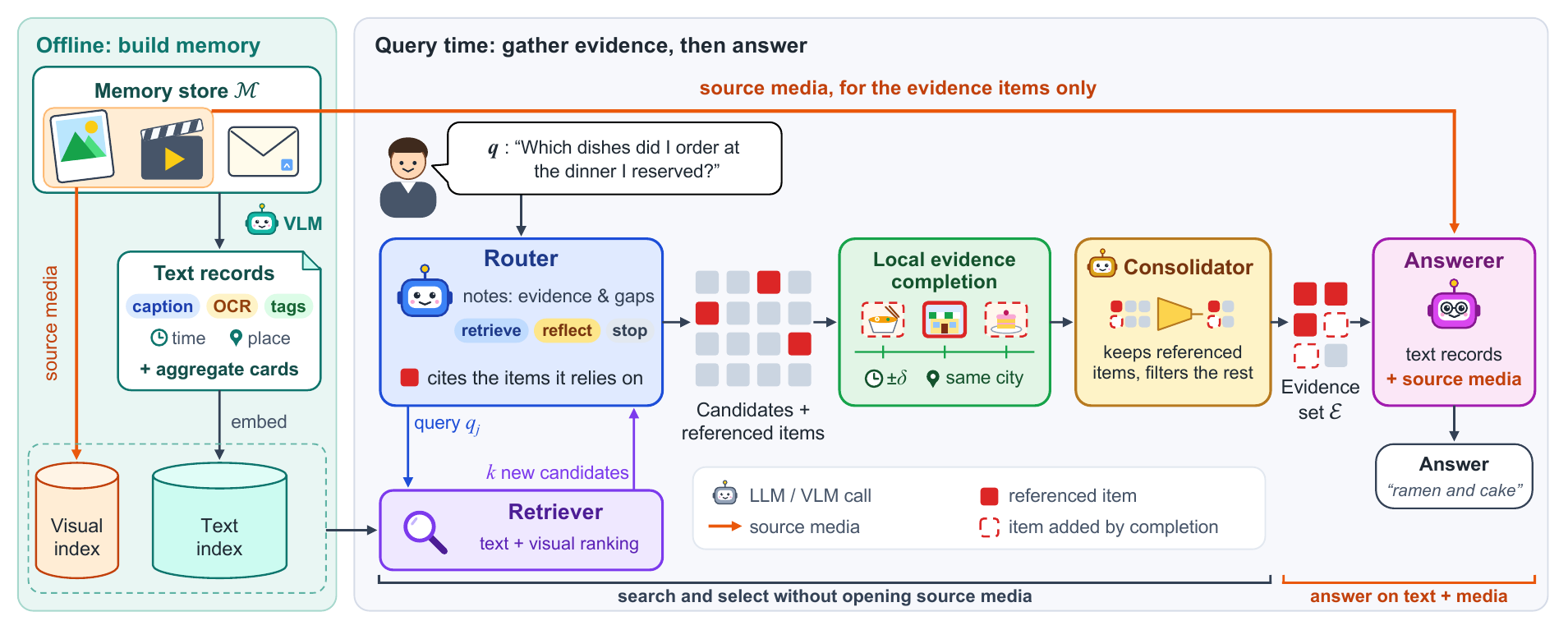}
	\end{center}
    \vspace{-0.38cm}
	\captionsetup{font=small}
    	\caption{\textbf{Overview of EviLoom.} The offline stage is on the left, and everything to its right runs only after the question is known. Solid red squares trace referenced items from the Router to the evidence set. Dashed red boxes mark items added by local evidence completion, and orange arrows show where source media enter the pipeline.}
	\label{main_framework}
\end{figure*}

Given a memory store $\mathcal{M}=\{m_i\}_{i=1}^{N}$ of images, videos, and emails and a question $q$, EviLoom produces an answer grounded in an evidence set $\mathcal{E}$ of at most $K$ items, which serves as the answer context. Our key idea is to separate searchable memory, which is built offline without knowledge of any question, from the evidence assembled for a specific question. Two decisions are made only once the question is known: which records to combine, and which details to examine.

Three stages decide which records to combine. The Router retrieves over multiple rounds and identifies the items that its reasoning depends on, which we call referenced items. Local evidence completion then adds items close in time and place to the referenced items, and the Consolidator keeps the referenced items while fitting the evidence within $K$ items. The Answerer decides which details to examine by reading the source media of the items in $\mathcal{E}$, which is affordable because $\mathcal{E}$ is bounded. The referenced items thus carry, from stage to stage, which records the current question depends on (red in \cref{main_framework}). For the dinner in \cref{teaser_figure}, the Router cites the reservation email and the restaurant photo, local evidence completion adds the dish photos taken minutes later, the Consolidator keeps these items within the budget, and the Answerer identifies the dishes from their pixels. The rest of this section describes the memory and these four stages in order.

\subsection{Query-Agnostic Memory}

The store is too large to inspect item by item at query time, so the offline stage converts every item into a searchable text record and keeps the source media unchanged. The record $d_i$ of an image or video holds a caption, OCR text, and tags generated by a vision-language model (VLM), together with the capture timestamp $t_i$ and the reverse-geocoded location, whose city we denote $\mathrm{city}(i)$. An email record holds the timestamp, a summary, and the body. Some questions need a value aggregated over too many items to retrieve completely or fit in the answer context, such as the total spending at a merchant. We therefore add a set $\mathcal{C}$ of aggregate cards, ordinary retrievable records that each state one such value. We index the corpus $\mathcal{D}=\mathcal{M}\cup\mathcal{C}$ with text embeddings of all records and visual embeddings of the source images and videos. We refer to every item and card by its index, so the sets defined below contain indices, and $d_i$ denotes the record of $i$, with each card serving as its own record.

\subsection{Query-Guided Retrieval}

Some records a question needs are reachable only through others. For example, a question asks which dishes the user ordered at a reserved dinner, and the reservation email must establish the date and restaurant before the restaurant photos can be found. A Router built on a large language model (LLM) therefore retrieves over multiple rounds and rewrites the query from the evidence found so far.

The Router maintains two working notes: the evidence collected so far, $e_j$, and the remaining gaps, $g_j$, both empty before the first round. In round $j$, it reads the $k$ new candidates $\mathcal{B}_j$ retrieved for the query $q_j$, with $q_1=q$, and updates its state:
\begin{equation}
\resizebox{0.89\columnwidth}{!}{$\displaystyle
(e_j, g_j, \mathcal{R}_j, \mathrm{act}_j, q_{j+1})
= \mathrm{Router}\big(
q, e_{j-1}, g_{j-1},
\{d_i\}_{i\in\mathcal{B}_j}
\big)
$}
\label{eq:router}
\end{equation}
where $\mathcal{R}_j$ holds the items cited in round $j$ and $\text{act}_j\in\{\text{retrieve},\text{reflect},\text{stop}\}$ is the chosen action. The retrieve action issues a new query $q_{j+1}$ that targets the remaining gaps, the reflect action sets $q_{j+1}=q_j$ so that the next round reads the next $k$ candidates for the same query, and the stop action ends the search once no gaps remain. The loop ends after $J\le T$ rounds.

In each round, a retriever ranks all records by the cosine similarity of their text embeddings to $q_j$. Because a text record can miss visual content that the query names, at most $c_v$ media items whose visual similarity to $q_j$ exceeds a threshold $\tau$ are fused into this ranking by weighted reciprocal rank fusion (RRF)~\citep{10.1145/1571941.1572114}, and the top-$k$ items not returned in earlier rounds form $\mathcal{B}_j$. The threshold and the cap admit only confident visual matches. Personal questions often refer to an event, such as a trip, whose dates and city narrow the search. If the question names an event that can be dated from the store, items inside its time window and items in its city receive additive bonuses $\beta_t$ and $\beta_c$, respectively, on both similarities used for ranking.

The referenced items $\mathcal{R}\subseteq\mathcal{B}$ are the candidates that the Router cites in its evidence notes, ordered by first citation across rounds. They include intermediate items in multi-hop reasoning, such as the reservation email, which mentions no dish, as well as items that directly support the answer. When the loop ends, the Router has produced the candidate pool $\mathcal{B}=\bigcup_{j=1}^{J}\mathcal{B}_j$, the referenced items $\mathcal{R}$, the query sequence $Q=(q_1,\dots,q_J)$, and the final evidence notes $e_J$.

\subsection{Local Evidence Completion}

The candidate pool can still miss evidence that the question needs. People often take several photos of one moment within a few minutes, and the offline descriptions of these shots are nearly identical or uninformative. Retrieval therefore recovers only part of such a burst. In the running example, retrieval finds a photo of the restaurant but misses the dish photos taken minutes later, which are exactly the ones the question asks about. The same failure affects questions that enumerate the photos of an event and questions whose decisive detail appears only in a missed shot.

Rather than linking photos into events offline, we form candidate associations on demand using city and timestamp metadata, and only around the images that the current question depends on, namely the referenced images.

We call the referenced images, $\mathcal{P}=\{p\in\mathcal{R} \mid p \text{ is an image}\}$, the anchor images. For each anchor image $p\in\mathcal{P}$, we define its neighborhood as
\begin{equation}
\resizebox{0.89\columnwidth}{!}{$\displaystyle
\mathcal{N}(p)=
\big\{
\,i\in\mathcal{M}\setminus\mathcal{B}
\mid i\ \text{is an image},
\ \mathrm{city}(i)=\mathrm{city}(p),
\ |t_i-t_p|\le\delta
\,\big\}
$}
\label{eq:local_completion}
\end{equation}
and keep up to $n_{\mathrm{nb}}$ members of $\mathcal{N}(p)$, those closest in time to $p$, since they are the most likely to belong to the same moment. We merge the proposals of all anchors, remove duplicates, order them by their smallest time difference to any anchor, and keep at most $n_{\max}$ of them as the additions $\mathcal{A}$. The expanded candidate pool is $\mathcal{B}^{+}=\mathcal{B}\cup\mathcal{A}$. In the running example, the restaurant photo is an anchor image, so the dish photos taken in the same city within $\delta$ of it enter $\mathcal{B}^{+}$, while photos from other evenings stay out.

Completion uses only capture metadata and makes no model calls. Its additions are appended to the pool without changing the retrieval ranking, and the Consolidator decides which of them to keep.

\subsection{Bounded Evidence Consolidation}

The expanded pool is built for recall and holds up to $Tk+n_{\max}$ items, many of them retrieved for intermediate queries. Passing them all on would distract the Answerer~\citep{shi2023largelanguagemodelseasily} and make reading their source media in the next stage too costly. The Consolidator therefore compresses the evidence to at most $K$ items without breaking the reasoning chain.

The first $K_{\mathrm{ref}}$ referenced items form the set $\mathcal{R}^{*}$, which enters the evidence set without review and is placed first, so that the evidence set opens with the reasoning chain in the order that the Router followed. Judged against the question alone, the reservation email would be discarded because it mentions no dish, although the rest of the chain depends on it. Setting $K_{\mathrm{ref}}<K$ leaves room for the items that the Consolidator selects. From the remaining candidates, the Consolidator selects at most $K-|\mathcal{R}^{*}|$ items with a single LLM call over their text records:
\begin{equation}
\resizebox{0.89\columnwidth}{!}{$\displaystyle
\mathcal{E}
=
\mathcal{R}^{*}
\cup
\mathrm{Consolidator}\big(
q,\,Q,\,e_J,\,
\{d_i\}_{i\in\mathcal{B}^{+}\setminus\mathcal{R}^{*}}
\big),
\qquad
|\mathcal{E}|\le K.
$}
\label{eq:consolidator}
\end{equation}

The Consolidator is conditioned on the Router's query sequence $Q$ and final evidence notes $e_J$, and judges each candidate against the last query $q_J$ as well as $q$, because the items that resolve a multi-hop question often match the final sub-query best. We also instruct it to adapt the evidence size to the question type, keeping many items for list questions and only directly supporting items for single-fact questions.

\subsection{Answering from Source Media}

Offline descriptions may omit or misread details. The record of a dish photo may state only that it shows a plate of food, whereas the question asks which dish it is. EviLoom therefore opens the source media, but only for the evidence set, which is affordable because $\mathcal{E}$ is bounded. The Answerer, a multimodal LLM, receives $q$ and $\mathcal{E}$. Emails and aggregate cards are provided as text. Each image comes with its text record and source image, and each video with its text record and uniformly sampled frames, with at most $F_v$ frames per video and $F$ frames per question. A header with the item's ID, timestamp, and location precedes each image or group of frames and links the pixels to their record. The two views are complementary: the record supplies the capture time, the location, and a description of the content, and the pixels supply fine-grained details that the description omits.

Across the four stages, neither the number of model calls nor the amount of content they read grows with the size of the store. For each question, the Router makes at most $T$ LLM calls that each read $k$ text records, local evidence completion makes no model call, the Consolidator makes one, and the Answerer makes one call that reads at most $K$ items and $F$ frames.
\section{Experiments}
\label{sec:experiment}

We describe the experimental settings (\cref{sec:exp_settings}), compare EviLoom with existing methods (\cref{sec:main_results}), evaluate it on questions that require more evidence (\cref{sec:hard}), and analyze the contribution of each stage (\cref{sec:ablation}).

\subsection{Experimental Settings}
\label{sec:exp_settings}
\paragraph{Benchmarks.} We evaluate multimodal memory-augmented reasoning on ATM-Bench~\citep{mei2026accordingmelongtermpersonalized} and MultiHaystack~\citep{xu2026multihaystackbenchmarkingmultimodalretrieval}. ATM-Bench contains 1,013 human-annotated questions grounded in approximately four years of personal emails, images, and videos, assessing capabilities such as personalized referential reasoning, memory updates, and multi-evidence composition. MultiHaystack comprises 747 questions over a corpus of 46,260 images, videos, and documents. Each question requires retrieving a unique supporting item and performing evidence-grounded reasoning. We additionally evaluate on ATM-Bench-Hard, the challenging split released with ATM-Bench, whose questions require on average 6.3 evidence items drawn from multiple sources, compared with 1.6 for ATM-Bench.

\paragraph{Baselines.} We compare EviLoom with the memory systems A-MEM~\citep{xu2025amemagenticmemoryllm}, MemoryOS~\citep{kang2025memoryosaiagent}, and MemPalace~\citep{mempalace2026}, the graph-based retriever HippoRAG 2~\citep{gutiérrez2025ragmemorynonparametriccontinual}, and ATM-RAG~\citep{mei2026accordingmelongtermpersonalized}, the retrieval baseline of ATM-Bench. ATM-RAG passes source images and video frames to the answerer, while the other baselines answer from text records.

\paragraph{Implementation Details.} We run all methods with two answering backbones, Qwen3-VL-8B-Instruct~\citep{bai2025qwen3vltechnicalreport} and GPT-5.6-Sol~\citep{openai2026gpt56}, to test whether the results generalize from an open-source to a proprietary model. In EviLoom, the Router and Consolidator use GPT-5.6-Luna~\citep{openai2026gpt56}. All methods use text-embedding-3-large for text retrieval, and EviLoom additionally uses Qwen3-VL-Embedding-8B~\citep{li2026qwen3vlembeddingqwen3vlrerankerunifiedframework} for visual retrieval. Hyperparameters are fixed across all questions and listed in the supplementary material. All results are averaged over three runs.

\paragraph{Evaluation Protocol.} Each question is scored by a metric that fits its answer type. Number questions are scored by exact match, list questions by the Jaccard index between the predicted and ground-truth lists, and open-ended questions by GPT-5-mini~\citep{singh2026openaigpt5card} as an LLM judge.

\subsection{Main Results}
\label{sec:main_results}

\begin{table}[t]
\centering
\caption{\textbf{Comparison with existing methods on ATM-Bench.} Scores (\%) are reported under the Qwen3-VL-8B-Instruct and GPT-5.6-Sol answering backbones for number (N), list (R), and open-ended (O) questions, together with the Question Type Score (QS), the mean score over all questions. The best result for each backbone is in \textbf{bold}.}
\label{tab:main_results}
\setlength{\tabcolsep}{8pt}
\renewcommand{\arraystretch}{1.1}
\begin{tabular}{lcccc}
\toprule
Method & N & R & O & QS \\
\midrule

\rowcolor{QwenLight}
\multicolumn{5}{c}{
  \textcolor{QwenBlue}{\textbf{Qwen3-VL-8B-Instruct Backbone}}
} \\
A-MEM      & 57.22 & 16.55 & 43.58 & 44.72 \\
HippoRAG 2 &59.44 & 39.57 & 41.83 & 47.78 \\
MemoryOS   & 46.11 & 11.51 & 37.94 & 37.22\\
MemPalace  & 62.78 & 42.44 & 46.30 & 51.63 \\
ATM-RAG     & 60.28 & 32.37 & 48.25 & 50.35\\

\rowcolor{OursYellow}

\textbf{EviLoom (Ours)}       & \textbf{65.28} & \textbf{47.48} & \textbf{50.58} & \textbf{55.38}\\

\midrule

\rowcolor{GPTLight}
\multicolumn{5}{c}{
  \textcolor{GPTPurple}{\textbf{GPT-5.6-Sol Backbone}}
} \\
A-MEM      &   73.05    &   65.94    &   71.21    &   71.14    \\
HippoRAG 2 &    77.50   &   65.97    &   64.79    & 69.47 \\
MemoryOS   &   59.72    &   61.54    &   63.23    &    61.75   \\
MemPalace  &    81.11   &    77.14   &    75.88   & 77.91 \\
ATM-RAG    & 79.44 & 75.34 & 76.85 & 77.56 \\
\rowcolor{OursYellow}
\textbf{EviLoom (Ours)}       & \textbf{84.17}      & \textbf{82.58}      &    \textbf{79.38}   &  \textbf{81.52}     \\
\bottomrule
\end{tabular}
\end{table}

\paragraph{Overall Performance.}
\cref{tab:main_results,tab:main_multihaystack} compare EviLoom with the baselines. EviLoom achieves the best result on every metric of both benchmarks under both answering backbones, whereas the strongest baseline changes with the metric: on ATM-Bench, MemPalace leads the baselines on number and list questions, and ATM-RAG on open-ended questions. On ATM-Bench, EviLoom improves QS over MemPalace by 3.8 percentage points with Qwen3-VL-8B-Instruct and by 3.6 points with GPT-5.6-Sol. On MultiHaystack, it improves overall accuracy over MemPalace by 4.2 points with GPT-5.6-Sol (\cref{fig:cost_accuracy}). Its margin on ATM-Bench is similar under an open-source 8B reader and a proprietary reader, which indicates that the gains come from how the evidence is assembled. List questions are the most sensitive to the reader. With Qwen3-VL-8B-Instruct, list scores range from 11.5 to 47.5 across methods, whereas with GPT-5.6-Sol they range from 61.5 to 82.6, so a weaker reader depends most on the evidence it receives when it must enumerate records.

\paragraph{Sources of Improvement.}
The gains follow the two decisions that EviLoom makes only after the question is known. The largest gains on ATM-Bench appear on list questions, where EviLoom outperforms the strongest baseline by 5.0 and 5.4 points under the two backbones. These questions require all records of an event, but retrieval recovers only part of a photo burst whose offline descriptions are nearly identical, and EviLoom adds the missed shots around the referenced images. On open-ended questions, EviLoom outperforms ATM-RAG, the only baseline that also passes source media to the reader, by 2.3 and 2.5 points, so this gap reflects which records reach the reader. Each group of baselines addresses only one of the two decisions. Memory systems and graph-based retrievers fix associations and descriptions in advance, and HippoRAG 2, which follows graph relations at query time, has the second-lowest open-ended score under both backbones. ATM-RAG retains source media but does not organize evidence around the question, and its list score with Qwen3-VL-8B-Instruct trails that of EviLoom by 15.1 points. \cref{sec:ablation} isolates the contribution of each stage.

\paragraph{Generalization to MultiHaystack.}
On MultiHaystack, which has no personal context and whose web-collected distractors closely resemble the unique supporting item of each question, EviLoom leads in all six categories under both backbones. With Qwen3-VL-8B-Instruct, the largest gains appear on MI and VPP, at 9.1 points each, and with GPT-5.6-Sol on FKR and CU, at 8.8 and 6.7 points. MI, VPP, and CU depend on details that offline descriptions often omit or misread, such as affiliations, timestamps, and sources shown in the content, the spatial layout of objects, and text embedded in images. The Answerer reads the source media of the evidence set together with their text records, two views that \cref{sec:ablation} shows to be complementary. FKR depends on locating the unique supporting item among similar distractors, which multi-round retrieval achieves by rewriting the query from the evidence found so far. Its gain over the strongest baseline is 8.8 points under both backbones, as expected for a gain that comes from retrieval. These results show that the advantages of EviLoom extend beyond personal memory to general multimodal retrieval and reasoning.

\paragraph{Efficiency.}
\cref{fig:cost_accuracy} plots accuracy against total online cost with GPT-5.6-Sol. EviLoom lies in the upper-left corner on both benchmarks. Its online cost is $5.6\times$ and $5.8\times$ lower than that of MemPalace on ATM-Bench and MultiHaystack, respectively, and $7.4\times$ and $8.0\times$ lower than that of ATM-RAG. It is even cheaper than HippoRAG 2, the least expensive baseline, while exceeding its QS on ATM-Bench by 12.1 points. Per question, EviLoom costs about \$0.02 on ATM-Bench and \$0.23 on MultiHaystack. The cost stays low because the evidence set holds at most $K$ items, so source media are read only for these items, and because the Consolidator selects the evidence in a single LLM call. The comparison with ATM-RAG is the most direct, since both methods pass source media to the reader. EviLoom is more accurate at a fraction of the cost, showing that bounding the evidence improves accuracy and reduces cost at the same time.

\begin{table}[t]
\centering
\caption{\textbf{Comparison with existing methods on MultiHaystack.} Scores (\%) are reported for the six task categories under the Qwen3-VL-8B-Instruct and GPT-5.6-Sol answering backbones: Visual Parsing and Positioning (VPP), Contextual Understanding (CU), Video Temporal Reasoning (VTR), Factual Knowledge Retrieval (FKR), Statistical Reasoning (SR), and Metadata Identification (MI). The best result for each backbone is in \textbf{bold}.}
\label{tab:main_multihaystack}

\begingroup
\setlength{\tabcolsep}{7pt}
\renewcommand{\arraystretch}{1.2}
\resizebox{\columnwidth}{!}{%
\begin{tabular}{l *{6}{c}}
    \toprule
    \textbf{Method} &
    \textbf{VPP} &
    \textbf{CU} &
    \textbf{VTR} &
    \textbf{FKR} &
    \textbf{SR} &
    \textbf{MI} \\
    \midrule

    \rowcolor{QwenLight}
    \multicolumn{7}{c}{
        \textcolor{QwenBlue}{
            \textbf{Qwen3-VL-8B-Instruct Backbone}
        }
    } \\
    
    A-MEM      & 48.48 & 40.00 & 38.64 & 35.29 & 30.53 & 42.81 \\
    HippoRAG 2 & 51.52 & 43.33 & 43.18 & 41.18 & 32.71 & 44.91 \\
    MemoryOS   & 54.55 & 56.67 & 47.73 & 44.12 & 34.89 & 44.56 \\
    MemPalace  & 63.64 & 60.00 & 56.82 & 50.00 & 42.06 & 53.33 \\
    ATM-RAG    & 60.61 & 53.33 & 52.27 & 50.00 & 39.25 & 47.72 \\

    \rowcolor{OursYellow}
    \textbf{EviLoom (Ours)} & \textbf{72.73} & \textbf{63.33} & \textbf{63.64} & \textbf{58.82} & \textbf{47.98} & \textbf{62.46} \\

    \midrule

    \rowcolor{GPTLight}
    \multicolumn{7}{c}{
        \textcolor{GPTPurple}{
            \textbf{GPT-5.6-Sol Backbone}
        }
    } \\

    A-MEM      & 69.70 & 63.33 & 63.64 & 58.82 & 66.67 & 62.46 \\
    HippoRAG 2 & 69.70 & 60.00 & 68.18 & 64.71 & 70.09 & 67.72 \\
    MemoryOS   & 66.67 & 66.67 & 65.91 & 61.76 & 71.03 & 64.21 \\
    MemPalace  & 75.76 & 70.00 & 77.27 & 67.65 & 76.64 & 76.49 \\
    ATM-RAG    & 72.73 & 73.33 & 72.73 & 70.59 & 76.32 & 74.04 \\

    \rowcolor{OursYellow}
    \textbf{EviLoom (Ours)} & \textbf{78.79} & \textbf{80.00} & \textbf{81.82} & \textbf{79.41} & \textbf{78.50} & \textbf{81.75} \\

    \bottomrule
\end{tabular}%
}
\endgroup
\end{table}

\definecolor{cAMEM}{HTML}{8C8C8C}
\definecolor{cHippo}{HTML}{4C72B0}
\definecolor{cMemOS}{HTML}{55A868}
\definecolor{cPalace}{HTML}{8172B3}
\definecolor{cATM}{HTML}{C68B4E}
\definecolor{cOurs}{HTML}{D1495B}

\pgfdeclareplotmark{fivestar}{%
  \pgfpathmoveto{\pgfpointpolar{90}{\pgfplotmarksize}}%
  \pgfpathlineto{\pgfpointpolar{126}{0.42\pgfplotmarksize}}%
  \pgfpathlineto{\pgfpointpolar{162}{\pgfplotmarksize}}%
  \pgfpathlineto{\pgfpointpolar{198}{0.42\pgfplotmarksize}}%
  \pgfpathlineto{\pgfpointpolar{234}{\pgfplotmarksize}}%
  \pgfpathlineto{\pgfpointpolar{270}{0.42\pgfplotmarksize}}%
  \pgfpathlineto{\pgfpointpolar{306}{\pgfplotmarksize}}%
  \pgfpathlineto{\pgfpointpolar{342}{0.42\pgfplotmarksize}}%
  \pgfpathlineto{\pgfpointpolar{18}{\pgfplotmarksize}}%
  \pgfpathlineto{\pgfpointpolar{54}{0.42\pgfplotmarksize}}%
  \pgfpathclose
  \pgfusepathqfillstroke
}

\pgfplotsset{
  costbase/.style={
    scale only axis,
    width=0.33\columnwidth,
    height=0.30\columnwidth,
    only marks,
    grid=major,
    grid style={dashed, gray!25},
    tick label style={font=\scriptsize},
    label style={font=\footnotesize},
    title style={font=\footnotesize\bfseries, yshift=-1.5ex},
    xlabel={Total online cost (\$)},
    every axis plot/.append style={mark size=2.2pt, line width=0.6pt},
  },
  mAMEM/.style={mark=*,           color=cAMEM,   fill=cAMEM!40},
  mHippo/.style={mark=square*,    color=cHippo,  fill=cHippo!40},
  mMemOS/.style={mark=triangle*,  color=cMemOS,  fill=cMemOS!40, mark size=2.8pt},
  mPalace/.style={mark=diamond*,  color=cPalace, fill=cPalace!40, mark size=2.8pt},
  mATM/.style={mark=pentagon*,    color=cATM,    fill=cATM!40},
  mOurs/.style={mark=fivestar,    color=cOurs,   mark size=4.6pt,
                mark options={fill=cOurs, draw=white, line width=0.5pt,
                              line join=round}},
}

\newcommand{\eviloomcover}[2]{%
  \begin{pgfonlayer}{axis background}
    \fill[cOurs, fill opacity=0.10] (axis cs:#1,#2) rectangle (rel axis cs:1,0);
  \end{pgfonlayer}
  \draw[cOurs!80, densely dashed, line width=0.5pt]
    ({rel axis cs:1,0} |- {axis cs:#1,#2}) -- (axis cs:#1,#2)
    -- ({axis cs:#1,#2} |- {rel axis cs:0,0});
}

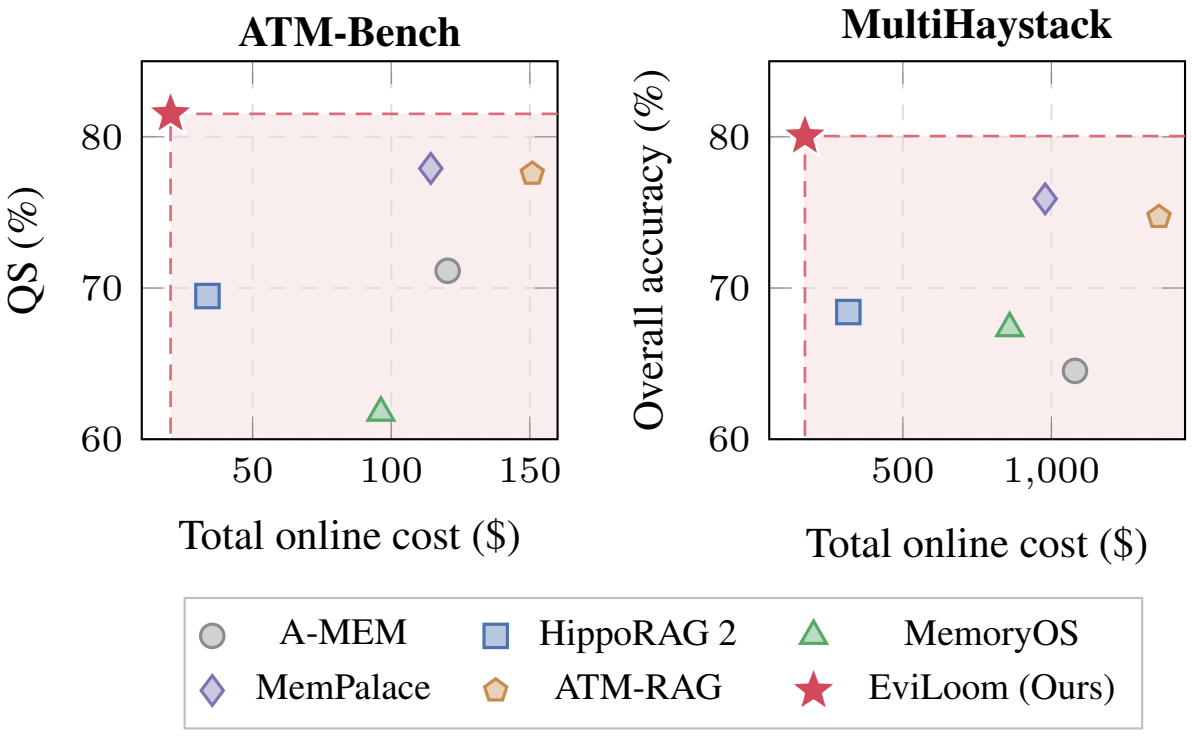
\begin{figure}[t]
\centering
\begin{tikzpicture}
\begin{groupplot}[
  group style={group size=2 by 1, horizontal sep=1.4cm},
  costbase,
  set layers,
]

\nextgroupplot[
  title={ATM-Bench},
  ylabel={QS (\%)},
  xmin=10, xmax=160,
  ymin=60, ymax=85,
  legend to name=costlegend,
  legend columns=3,
  legend style={font=\scriptsize, draw=gray!50, column sep=4pt,
                /tikz/every even column/.append style={column sep=8pt}},
]

\addlegendimage{mAMEM}   \addlegendentry{A-MEM}
\addlegendimage{mHippo}  \addlegendentry{HippoRAG 2}
\addlegendimage{mMemOS}  \addlegendentry{MemoryOS}
\addlegendimage{mPalace} \addlegendentry{MemPalace}
\addlegendimage{mATM}    \addlegendentry{ATM-RAG}
\addlegendimage{mOurs}   \addlegendentry{EviLoom (Ours)}

\eviloomcover{20.40}{81.52}
\addplot[mAMEM,   forget plot] coordinates {(120.35,    71.14)};
\addplot[mHippo,  forget plot] coordinates {(33.69,    69.47)};
\addplot[mMemOS,  forget plot] coordinates {(96.26,    61.75)};
\addplot[mPalace, forget plot] coordinates {(114.26,    77.91)};
\addplot[mATM,    forget plot] coordinates {(150.86,    77.56)};
\addplot[mOurs,   forget plot] coordinates {(20.40, 81.52)};

\nextgroupplot[
  title={MultiHaystack},
  ylabel={Overall accuracy (\%)},
  xmin=50, xmax=1450,
  ymin=60, ymax=85,
]
\eviloomcover{170.17}{80.05}
\addplot[mAMEM,   forget plot] coordinates {(1079.54,    64.52)};
\addplot[mHippo,  forget plot] coordinates {(316.35,    68.41)};
\addplot[mMemOS,  forget plot] coordinates {(859.60,    67.34)};
\addplot[mPalace, forget plot] coordinates {(979.21,    75.90)};
\addplot[mATM,    forget plot] coordinates {(1362.27,    74.70)};
\addplot[mOurs,   forget plot] coordinates {(170.17, 80.05)};

\end{groupplot}

\path (group c1r1.south west) -- (group c2r1.south east)
      coordinate[pos=0.5] (axesmid);
\node[anchor=north, inner sep=0pt, yshift=-4pt]
      at (axesmid |- group c1r1.outer south)
      {\pgfplotslegendfromname{costlegend}};
\end{tikzpicture}

\vspace{-0.2cm}
\captionsetup{font=small}
\caption{\textbf{Online cost vs. accuracy with the GPT-5.6-Sol backbone.} Cost is the total online cost of retrieval and answering over all questions in each benchmark. The upper left is better. EviLoom attains the highest accuracy at the lowest online cost on both benchmarks.}
\label{fig:cost_accuracy}
\vspace{-0.3cm}
\end{figure}

\subsection{Results on ATM-Bench-Hard}
\label{sec:hard}

\begin{table}[t]
\centering
\caption{\textbf{Results on ATM-Bench-Hard with the GPT-5.6-Sol backbone.} Scores (\%) are averaged over three runs on the 31 questions (6 number, 12 list, and 13 open-ended). Cost is the total online cost over the 31 questions. The best result in each column is in \textbf{bold}.}
\label{tab:hard}
\setlength{\tabcolsep}{5.2pt}
\renewcommand{\arraystretch}{1.1}
\begin{tabular}{lccccc}
\toprule
Method & N & R & O & QS & Cost (\$) \\
\midrule

\rowcolor{GPTLight}
\multicolumn{6}{c}{
  \textcolor{GPTPurple}{\textbf{GPT-5.6-Sol Backbone}}
} \\
A-MEM          & 33.3 & 56.9 & 38.5 & 44.6 & 5.92 \\
HippoRAG 2     & \textbf{50.0} & 50.3 & 46.2 & 48.5 & 4.23 \\
MemoryOS       & 16.7 & 56.4 & 38.5 & 41.2 & 3.66 \\
MemPalace      & 33.3 & 51.0 & 30.8 & 39.1 & 2.29 \\
ATM-RAG        & 33.3 & 61.2 & 38.5 & 46.3 & 6.46 \\
Harbor + Codex & 16.7 & \textbf{76.4} & 46.2 & 52.2 & 12.98 \\
\rowcolor{OursYellow}
\textbf{EviLoom (Ours)} & \textbf{50.0} & 66.9 & \textbf{53.8} & \textbf{58.2} & \textbf{1.87} \\
\bottomrule
\end{tabular}
\end{table}

\paragraph{Setup.} ATM-Bench-Hard tests whether the advantages of EviLoom hold when a question requires combining many evidence items. Its questions require on average 6.3 evidence items, compared with 1.6 for ATM-Bench (\cref{sec:exp_settings}). We compare EviLoom with the baselines of \cref{sec:main_results} and with Harbor + Codex, a coding agent described below. All methods use GPT-5.6-Sol as the answering backbone, and EviLoom uses the same hyperparameters as in \cref{sec:main_results}. All methods are scored with the protocol of \cref{sec:exp_settings}, cost is the online cost defined in the supplementary material, and results are averaged over three runs.

\paragraph{Harbor + Codex.} Harbor~\citep{merrill2026terminalbenchbenchmarkingagentshard} is an evaluation harness from the creators of Terminal-Bench that runs an agent on each task inside a sandboxed container. We use its built-in Codex agent, driven by GPT-5.6-Sol with the \texttt{xhigh} reasoning effort. For each question, Codex starts in a container that holds the question and the memory store, which consists of the text records together with the source images and videos. Codex inspects the memory files with shell commands, can open the source media to examine them, and returns its answer, which we score with the same protocol as the other methods.

\paragraph{Results.} \cref{tab:hard} reports the results. EviLoom achieves the highest QS, 58.2, which exceeds Harbor + Codex by 6.0 points and the strongest of the baselines in \cref{sec:main_results}, HippoRAG 2, by 9.7 points. It also achieves the best open-ended score and ties HippoRAG 2 on number questions. Harbor + Codex attains the highest list score, 76.4, and EviLoom ranks second at 66.9, above all baselines of \cref{sec:main_results}. EviLoom has the lowest online cost, \$1.87 for the 31 questions, which is $6.9\times$ lower than that of Harbor + Codex. The ranking of the baselines differs from that on ATM-Bench, where MemPalace is the strongest baseline, whereas EviLoom ranks first on both. Against the five baselines of \cref{tab:main_results}, the margin of EviLoom grows from 3.6 points on ATM-Bench to 9.7 points on ATM-Bench-Hard, whose questions require about four times as many evidence items.

\subsection{Ablation Study}
\label{sec:ablation}

\definecolor{abFull}{HTML}{D1495B}
\definecolor{abRouter}{HTML}{6F8FB5}
\definecolor{abCompletion}{HTML}{A9A9A9}

\begin{figure}[t]
\centering
\begin{tikzpicture}
\begin{axis}[
  ybar,
  bar width=8pt,
  width=\columnwidth,
  height=0.52\columnwidth,
  ymin=74, ymax=86,
  ytick={74,76,...,86},
  ylabel={Score (\%)},
  symbolic x coords={N,R,O,QS},
  xtick=data,
  xticklabels={Number (N), List (R), Open-ended (O), QS},
  enlarge x limits=0.15,
  ymajorgrids,
  grid style={dashed, gray!25},
  axis line style={gray!60},
  tick style={gray!60},
  tick label style={font=\scriptsize},
  label style={font=\footnotesize},
  legend style={at={(0.5,1.03)}, anchor=south, legend columns=3,
                draw=none, font=\scriptsize,
                /tikz/every even column/.append style={column sep=8pt}},
  legend image code/.code={\draw[#1] (0cm,-0.1cm) rectangle (0.25cm,0.1cm);},
]

\addplot[draw=abFull, fill=abFull!85] coordinates
  {(N,84.17) (R,82.58) (O,79.38) (QS,81.52)};

\addplot[draw=abRouter, fill=abRouter!75,
  point meta=explicit symbolic,
  nodes near coords,
  every node near coord/.append style={font=\tiny, rotate=90, anchor=west, color=black!70}]
  coordinates
  {(N,81.94)[$-$2.2] (R,78.78)[$-$3.8] (O,78.40)[$-$1.0] (QS,80.59)[$-$0.9]};

\addplot[draw=abCompletion, fill=abCompletion!70,
  point meta=explicit symbolic,
  nodes near coords,
  every node near coord/.append style={font=\tiny, rotate=90, anchor=west, color=black!70}]
  coordinates
  {(N,83.33)[$-$0.8] (R,78.87)[$-$3.7] (O,77.04)[$-$2.3] (QS,80.40)[$-$1.1]};

\legend{EviLoom (Full), w/o Router, w/o Completion}
\end{axis}
\end{tikzpicture}
\vspace{-0.2cm}
\captionsetup{font=small}
\caption{\textbf{Component ablation on ATM-Bench with the GPT-5.6-Sol backbone.} w/o Router retrieves with the original question in every round, which also disables local evidence completion. Numbers above the bars give the drop from the full model in percentage points.}
\label{fig:ablation}
\vspace{-0.3cm}
\end{figure}
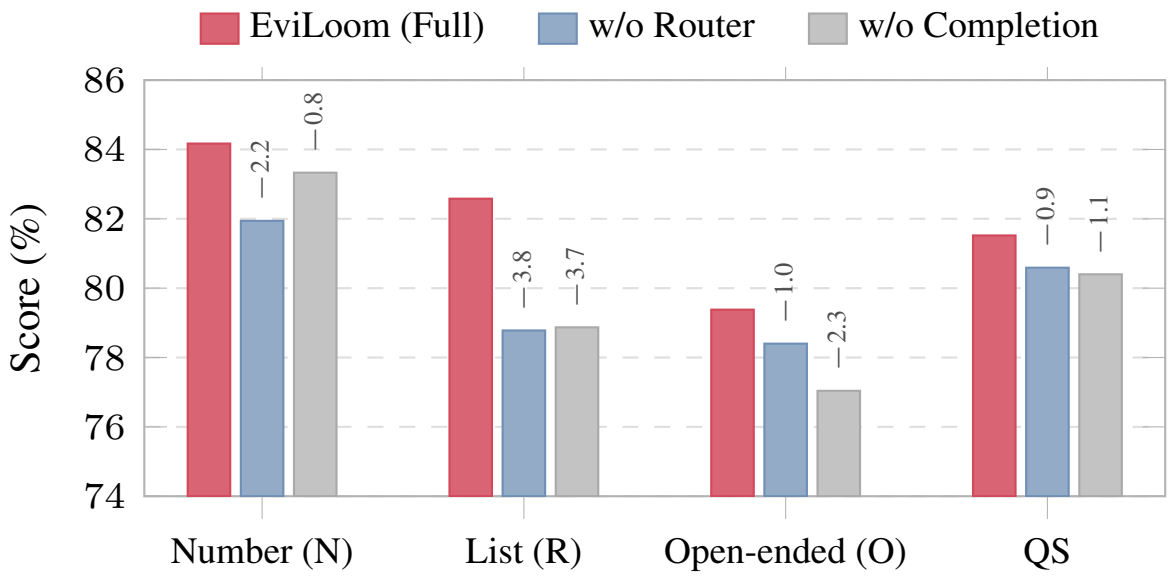

\definecolor{abmN}{HTML}{A9A9A9}
\definecolor{abmR}{HTML}{456B85}
\definecolor{abmO}{HTML}{D8A657}
\definecolor{abmQS}{HTML}{7A9A83}
\definecolor{abmOurs}{HTML}{D1495B}

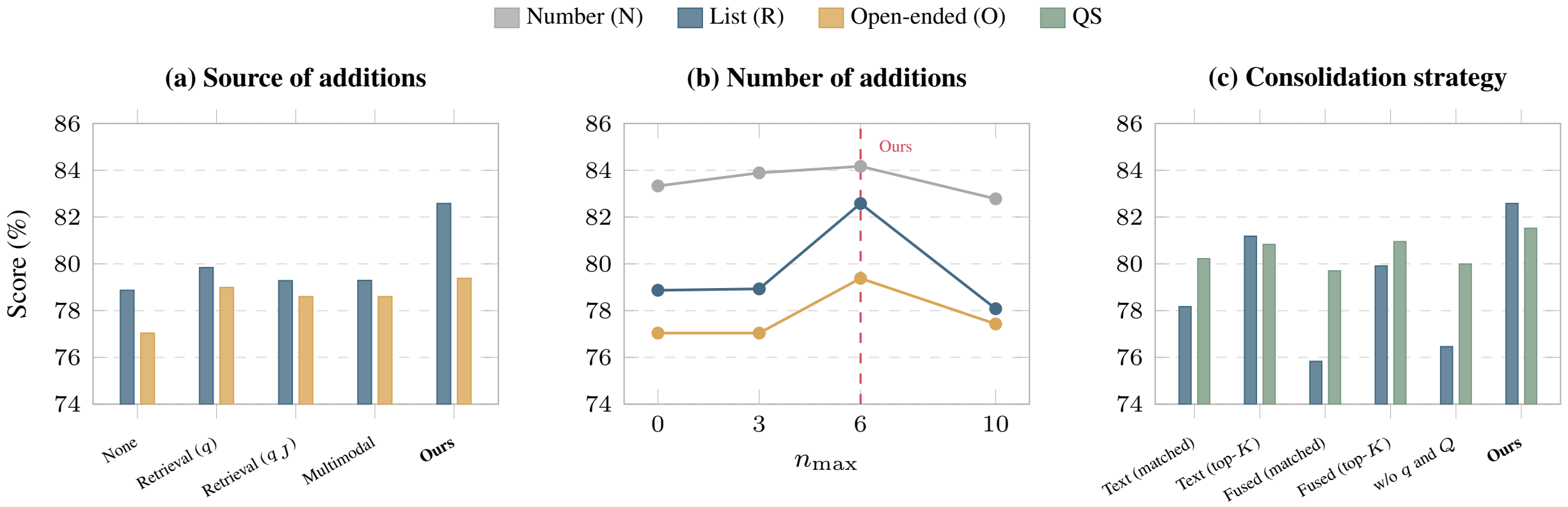
\begin{figure*}[t]
\centering
\begin{tikzpicture}
\begin{groupplot}[
  group style={group size=3 by 1, horizontal sep=1.3cm},
  scale only axis,
  width=0.24\textwidth,
  height=2.9cm,
  ymin=74, ymax=86,
  ytick={74,76,...,86},
  ymajorgrids,
  grid style={dashed, gray!25},
  axis line style={gray!60},
  tick style={gray!60},
  tick label style={font=\scriptsize},
  label style={font=\footnotesize},
  title style={font=\footnotesize\bfseries},
]

\nextgroupplot[
  title={(a) Source of additions},
  ylabel={Score (\%)},
  ybar,
  bar width=4pt,
  symbolic x coords={none,rq,rqj,mm,ours},
  xtick=data,
  xticklabels={{None}, {Retrieval ($q$)}, {Retrieval ($q_J$)}, {Multimodal}, {\textbf{Ours}}},
  xticklabel style={rotate=30, anchor=north east, font=\tiny},
  enlarge x limits=0.14,
]
\addplot[draw=abmR, fill=abmR!80] coordinates
  {(none,78.87) (rq,79.84) (rqj,79.28) (mm,79.29) (ours,82.58)};
\addplot[draw=abmO, fill=abmO!80] coordinates
  {(none,77.04) (rq,78.99) (rqj,78.60) (mm,78.60) (ours,79.38)};

\nextgroupplot[
  title={(b) Number of additions},
  xmin=-1, xmax=11,
  xtick={0,3,6,10},
  xlabel={$n_{\max}$},
  legend to name=ablDesignLegend,
  legend columns=4,
  legend style={draw=none, font=\scriptsize,
                /tikz/every even column/.append style={column sep=8pt}},
  legend image code/.code={\draw[#1] (0cm,-0.1cm) rectangle (0.25cm,0.1cm);},
]
\addlegendimage{draw=abmN,  fill=abmN!80}  \addlegendentry{Number (N)}
\addlegendimage{draw=abmR,  fill=abmR!80}  \addlegendentry{List (R)}
\addlegendimage{draw=abmO,  fill=abmO!80}  \addlegendentry{Open-ended (O)}
\addlegendimage{draw=abmQS, fill=abmQS!80} \addlegendentry{QS}

\draw[dashed, abmOurs, line width=0.6pt] (axis cs:6,74) -- (axis cs:6,86);
\node[font=\tiny, text=abmOurs, anchor=north west] at (axis cs:6.2,85.8) {Ours};

\addplot[color=abmN, mark=*, mark size=1.5pt, line width=0.8pt, forget plot]
  coordinates {(0,83.33) (3,83.89) (6,84.17) (10,82.78)};
\addplot[color=abmR, mark=*, mark size=1.5pt, line width=0.8pt, forget plot]
  coordinates {(0,78.87) (3,78.93) (6,82.58) (10,78.08)};
\addplot[color=abmO, mark=*, mark size=1.5pt, line width=0.8pt, forget plot]
  coordinates {(0,77.04) (3,77.04) (6,79.38) (10,77.43)};

\nextgroupplot[
  title={(c) Consolidation strategy},
  ybar,
  bar width=3.5pt,
  symbolic x coords={tm,tk,fm,fk,woq,ours},
  xtick=data,
  xticklabels={{Text (matched)}, {Text (top-$K$)}, {Fused (matched)}, {Fused (top-$K$)}, {w/o $q$ and $Q$}, {\textbf{Ours}}},
  xticklabel style={rotate=30, anchor=north east, font=\tiny},
  enlarge x limits=0.12,
]
\addplot[draw=abmR, fill=abmR!80] coordinates
  {(tm,78.17) (tk,81.18) (fm,75.83) (fk,79.91) (woq,76.46) (ours,82.58)};
\addplot[draw=abmQS, fill=abmQS!80] coordinates
  {(tm,80.22) (tk,80.83) (fm,79.70) (fk,80.95) (woq,79.99) (ours,81.52)};

\end{groupplot}

\node[anchor=south, inner sep=0pt, yshift=4pt] at (group c2r1.outer north)
      {\pgfplotslegendfromname{ablDesignLegend}};
\end{tikzpicture}

\vspace{-0.2cm}
\captionsetup{font=small}
\caption{\textbf{Design ablations of local evidence completion and consolidation on ATM-Bench with the GPT-5.6-Sol backbone.} (a) Source of the additions: none (w/o Completion), the same number of images retrieved by $q$ or by $q_J$, multimodal neighbors that also admit videos and emails, and the anchored images of EviLoom. (b) Maximum number of additions $n_{\max}$, where 0 corresponds to w/o Completion and EviLoom uses 6. (c) Consolidation by text or fused similarity ranking, keeping as many items as EviLoom (matched) or $K$ items (top-$K$), and by the Consolidator without the question and sub-queries.}
\label{fig:ablation_design}
\vspace{-0.3cm}
\end{figure*}

\definecolor{amFull}{HTML}{D1495B}
\definecolor{amText}{HTML}{6F8FB5}
\definecolor{amMedia}{HTML}{A9A9A9}
\definecolor{amCons}{HTML}{D8A657}

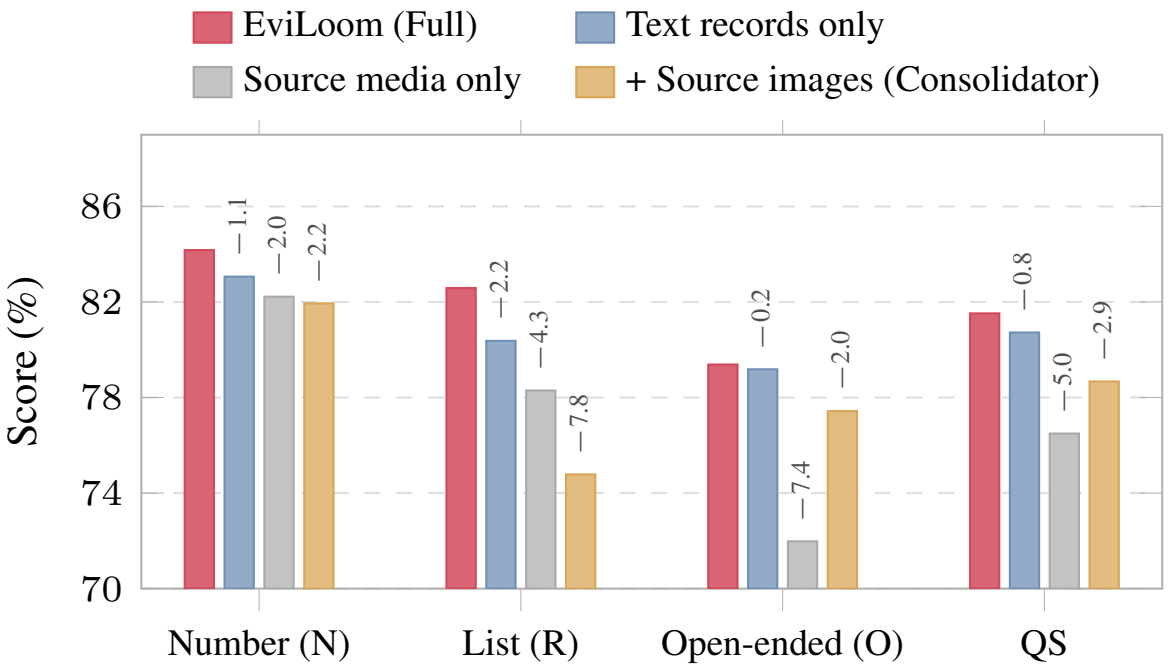
\begin{figure}[t]
\centering
\begin{tikzpicture}
\begin{axis}[
  ybar,
  bar width=5.5pt,
  width=\columnwidth,
  height=0.55\columnwidth,
  ymin=70, ymax=89,
  ytick={70,74,...,86},
  ylabel={Score (\%)},
  symbolic x coords={N,R,O,QS},
  xtick=data,
  xticklabels={Number (N), List (R), Open-ended (O), QS},
  enlarge x limits=0.15,
  ymajorgrids,
  grid style={dashed, gray!25},
  axis line style={gray!60},
  tick style={gray!60},
  tick label style={font=\scriptsize},
  label style={font=\footnotesize},
  legend style={at={(0.5,1.03)}, anchor=south, legend columns=2, cells={anchor=west},
                draw=none, font=\scriptsize,
                /tikz/every even column/.append style={column sep=8pt}},
  legend image code/.code={\draw[#1] (0cm,-0.1cm) rectangle (0.25cm,0.1cm);},
]

\addplot[draw=amFull, fill=amFull!85] coordinates
  {(N,84.17) (R,82.58) (O,79.38) (QS,81.52)};

\addplot[draw=amText, fill=amText!75,
  point meta=explicit symbolic,
  nodes near coords,
  every node near coord/.append style={font=\tiny, rotate=90, anchor=west, color=black!70}]
  coordinates
  {(N,83.06)[$-$1.1] (R,80.37)[$-$2.2] (O,79.18)[$-$0.2] (QS,80.72)[$-$0.8]};

\addplot[draw=amMedia, fill=amMedia!70,
  point meta=explicit symbolic,
  nodes near coords,
  every node near coord/.append style={font=\tiny, rotate=90, anchor=west, color=black!70}]
  coordinates
  {(N,82.22)[$-$2.0] (R,78.29)[$-$4.3] (O,71.98)[$-$7.4] (QS,76.49)[$-$5.0]};

\addplot[draw=amCons, fill=amCons!75,
  point meta=explicit symbolic,
  nodes near coords,
  every node near coord/.append style={font=\tiny, rotate=90, anchor=west, color=black!70}]
  coordinates
  {(N,81.94)[$-$2.2] (R,74.78)[$-$7.8] (O,77.43)[$-$2.0] (QS,78.67)[$-$2.9]};

\legend{EviLoom (Full), Text records only, Source media only, + Source images (Consolidator)}
\end{axis}
\end{tikzpicture}
\vspace{-0.2cm}
\captionsetup{font=small}
\caption{\textbf{Where source media enter, on ATM-Bench with the GPT-5.6-Sol backbone.} EviLoom passes both the text records and the source media of the evidence set to the Answerer, and to no earlier stage. Text records only and Source media only remove the pixels or the media descriptions at the Answerer, and + Source images also shows source images to the Consolidator. Numbers above the bars give the drop from the full model in percentage points.}
\label{fig:ablation_media}
\vspace{-0.3cm}
\end{figure}

We ablate each stage of EviLoom on ATM-Bench with GPT-5.6-Sol as the Answerer (\cref{fig:ablation,fig:ablation_design,fig:ablation_media}). Each variant modifies one stage, reuses the outputs of the preceding stages from the full model, and runs all later stages unchanged. The exception is w/o Router, which reruns retrieval with the original question in each of the $T$ rounds and produces no referenced items, so neither the protection of $\mathcal{R}^{*}$ nor local evidence completion takes place. \cref{tab:ablation_full} lists the complete results.

\paragraph{Retrieval and Completion Act Together.}
The Router and completion improve different question types and are most effective together (\cref{fig:ablation}). Removing completion reduces QS by 1.1 points, mostly on list and open-ended questions, by 3.7 and 2.3 points. Removing the Router, which reduces retrieval to the original question and also disables completion, reduces QS by 0.9 points. Without completion, the Router improves number questions by 1.4 points over single-query retrieval, as their values often become retrievable only after an earlier round identifies the subject, such as the merchant whose total spending is requested. It lowers open-ended questions by 1.4 points, as it stops once no gaps remain and spends later rounds on sub-queries, whereas single-query retrieval spends all $Tk$ slots on the original question and covers more shots of the queried moment, where open-ended details often appear. Adding images retrieved by $q$ to the pool of the Router recovers this loss, raising the open-ended score from 77.0 to 79.0 (\cref{fig:ablation_design}a). Completion recovers these shots from the referenced images, and with both components the full model exceeds w/o Router on every question type. On list questions, neither the Router alone nor single-query retrieval exceeds 79 points, whereas the full model reaches 82.6. The Router thus contributes mainly through its referenced items, which both direct multi-hop retrieval and anchor completion.

\paragraph{Completion Depends on Spatiotemporal Anchors.}
\cref{fig:ablation_design}a changes the source of the additions. Retrieval by $q$ or by $q_J$ adds the same number of images per question as the full model, taken from the top of the ranking for the original question or the last query, and multimodal neighbors also admits videos and emails near each anchor image. All three keep the list score between 79.3 and 79.8, close to w/o Completion (78.9) and far below the full model (82.6). Retrieval returns images that resemble the query, often near-duplicates or shots of other events, whereas list questions need the shots taken at the referenced moment, whose descriptions need not resemble the query. Videos and emails take slots from these shots. \cref{fig:ablation_design}b changes the number of additions. Both $n_{\max}=3$ and $n_{\max}=10$ lower every question type, and their list scores fall to the level of w/o Completion: three additions cannot cover a burst, whereas ten reach beyond the referenced moment and compete with retrieved candidates for the $K$ slots. Number questions change least across these settings, whereas list and open-ended questions, which depend on the photos of an event, change most. Since the Jaccard index penalizes both missing and extra items, additions help only when they are relevant and few.

\paragraph{Consolidation Needs the Reasoning Trace.}
\cref{fig:ablation_design}c replaces the Consolidator with a text or fused similarity ranking against $q_J$, which keeps $\mathcal{R}^{*}$ first and then as many items as the full model (matched) or all $K$ items (top-$K$). At matched count, the list score drops by 4.4 and 6.8 points, so which items are kept matters, and the Consolidator relies on the query sequence and evidence notes to recognize the records of the target event. Filling all $K$ slots narrows the QS gap to 0.7 and 0.6 points while passing more items to the Answerer. Without $q$ and $Q$, the list score drops by 6.1 points, as the Consolidator can no longer tell list questions from single-fact questions and adapt the evidence size accordingly.

\paragraph{Source Media Enter After the Evidence Is Bounded.}
\cref{fig:ablation_media} varies where source media enter. Showing the source images of each anchor image and up to three temporal neighbors to the Consolidator (+ Source images) lowers QS by 2.9 points and the list score by 7.8 points, since shots of one burst look redundant in pixels and are pruned. At the Answerer, text records only lowers QS by 0.8 points. List questions drop the most, by 2.2 points, as the Answerer must decide for each photo whether it shows the requested content, which its description may leave unclear. The open-ended score drops by only 0.2 points, so the gain over ATM-RAG on these questions comes mainly from which records reach the Answerer. Source media only keeps the pixels and headers but removes the captions, OCR text, and tags, and lowers QS by 5.0 points, as text and small objects are hard to read at 256 pixels. The descriptions are thus indispensable, and the source media add the details that they omit. The Consolidator should therefore organize the evidence from text records, and the Answerer should read the source media only once the evidence set is bounded.

\paragraph{Summary.}
The ablations trace the gains of EviLoom to the two decisions that it makes after the question is known. Which records to combine depends on the referenced items: they direct multi-hop retrieval (\cref{fig:ablation}), anchor local evidence completion (\cref{fig:ablation_design}a and b), and guide consolidation together with the query sequence (\cref{fig:ablation_design}c). Which details to examine depends on reading the source media at the right stage: the Answerer reads them together with the text records, once the evidence set is bounded (\cref{fig:ablation_media}).

\begin{table}[t]
\centering
\caption{\textbf{Complete ablation results on ATM-Bench with the GPT-5.6-Sol backbone.} Scores (\%) are averaged over three runs. $\Delta$QS is the change in QS from the full model. Each variant modifies one stage and reuses the outputs of the preceding stages from the full model, except w/o Router, which reruns retrieval.}
\label{tab:ablation_full}
\footnotesize
\setlength{\tabcolsep}{3.2pt}
\renewcommand{\arraystretch}{1.1}
\begin{tabular}{lccccc}
\toprule
Variant & N & R & O & QS & $\Delta$QS \\
\midrule
\rowcolor{OursYellow}
EviLoom (full) & 84.17 & 82.58 & 79.38 & 81.52 & -- \\
\midrule
\multicolumn{6}{l}{\textit{Query-guided retrieval}} \\
w/o Router & 81.94 & 78.78 & 78.40 & 80.59 & $-$0.93 \\
\midrule
\multicolumn{6}{l}{\textit{Local evidence completion}} \\
w/o Completion & 83.33 & 78.87 & 77.04 & 80.40 & $-$1.12 \\
Multimodal neighbors & 83.06 & 79.29 & 78.60 & 80.28 & $-$1.24 \\
Retrieval by $q$, equal count & 82.78 & 79.84 & 78.99 & 80.45 & $-$1.07 \\
Retrieval by $q_J$, equal count & 82.78 & 79.28 & 78.60 & 80.18 & $-$1.34 \\
$n_{\max}=3$ & 83.89 & 78.93 & 77.04 & 79.74 & $-$1.78 \\
$n_{\max}=10$ & 82.78 & 78.08 & 77.43 & 79.42 & $-$2.10 \\
\midrule
\multicolumn{6}{l}{\textit{Bounded evidence consolidation}} \\
Fused ranking, top-$K$ & 84.44 & 79.91 & 78.79 & 80.95 & $-$0.57 \\
Fused ranking, matched count & 82.50 & 75.83 & 78.79 & 79.70 & $-$1.82 \\
Text ranking, top-$K$ & 83.89 & 81.18 & 78.60 & 80.83 & $-$0.69 \\
Text ranking, matched count & 83.33 & 78.17 & 78.60 & 80.22 & $-$1.30 \\
w/o question and sub-queries & 83.61 & 76.46 & 78.40 & 79.99 & $-$1.53 \\
+ Source images & 81.94 & 74.78 & 77.43 & 78.67 & $-$2.85 \\
\midrule
\multicolumn{6}{l}{\textit{Answering from source media}} \\
Text records only & 83.06 & 80.37 & 79.18 & 80.72 & $-$0.80 \\
Source media only & 82.22 & 78.29 & 71.98 & 76.49 & $-$5.03 \\
\bottomrule
\end{tabular}
\end{table}

\section{Conclusion}
\label{sec:conclusion}
We presented EviLoom, a framework that keeps searchable records alongside the source media of a multimodal memory and decides only after the question is known which records to combine and which details to examine. Images referenced during retrieval anchor local evidence completion, consolidation preserves the key evidence within a bounded set, and the reader inspects the source media of this set directly. The number of model calls and the amount of media read per question are bounded by fixed budgets and do not grow with the size of the memory. On benchmarks for personal long-term memory and general-domain multimodal retrieval, EviLoom achieves state-of-the-art results under both open-source and proprietary backbones at the lowest online cost, and its margin grows on questions that require combining more evidence. Ablations show that completion is effective because of its spatiotemporal anchors, and that source media complement the text records once the evidence is bounded. These results indicate that deferring evidence assembly to query time improves accuracy and efficiency together.

\clearpage


{
    \small
    \bibliographystyle{ieeenat_fullname}
    \bibliography{main}
}

\clearpage
\setcounter{page}{1}
\maketitlesupplementary
\appendix

\newcommand{\ph}[1]{\textit{\{#1\}}}

\noindent This supplementary material provides the ethics and privacy statement (\cref{sec:ethic}), the implementation details of EviLoom (\cref{sec:supp_impl}), the evaluation and cost accounting protocol (\cref{sec:supp_eval}), and the prompts used by each stage (\cref{sec:supp_prompts}).

\section{Ethics and Privacy Statement}
\label{sec:ethic}
This work does not involve collecting new data from human participants. No personal data was gathered by the authors, and no user data from Microsoft products or services was used. All experiments use two existing public research benchmarks under their published licenses: ATM-Bench and MultiHaystack. We used ATM-Bench, which contains personal emails, images and videos, only as released by its creators and for evaluation; we did not attempt to identify any individual or redistribute the data.

\section{Implementation Details}
\label{sec:supp_impl}

\paragraph{Models.} The Router and the Consolidator use GPT-5.6-Luna. The Answerer uses either Qwen3-VL-8B-Instruct or GPT-5.6-Sol, the latter with the \texttt{xhigh} reasoning effort and at most 6{,}000 output tokens. Text retrieval uses text-embedding-3-large (3{,}072 dimensions). Visual retrieval uses Qwen3-VL-Embedding-8B (4{,}096 dimensions): source images and videos are embedded offline, and each query $q_j$ is embedded as text into the same space at query time. Open-ended questions are judged by GPT-5-mini (\cref{sec:supp_eval}). All results in the main paper and in this supplementary material are averaged over three runs.

\paragraph{Hyperparameters.} \cref{tab:supp_hparams} lists all hyperparameters of EviLoom. They are fixed across all questions and benchmarks, and the symbols follow \cref{sec:eviloom} of the main paper.

\begin{table}[h]
\centering
\caption{\textbf{Hyperparameters of EviLoom.} All values are fixed across questions, benchmarks, and answering backbones.}
\label{tab:supp_hparams}
\footnotesize
\setlength{\tabcolsep}{4pt}
\renewcommand{\arraystretch}{1.1}
\begin{tabular}{llr}
\toprule
Symbol & Description & Value \\
\midrule
\multicolumn{3}{l}{\textit{Query-guided retrieval}} \\
$T$ & Maximum number of retrieval rounds & 3 \\
$k$ & New candidates per round & 20 \\
-- & Maximum consecutive reflect actions & 1 \\
$\tau$ & Visual similarity threshold & 0.30 \\
$c_v$ & Maximum visual items fused per round & 5 \\
$w_v$ & RRF weight of the visual ranking & 0.75 \\
$\kappa$ & RRF constant & 60 \\
$\beta_t$ & Bonus for items in the event time window & 0.05 \\
$\beta_c$ & Bonus for items in the event city & 0.03 \\
\midrule
\multicolumn{3}{l}{\textit{Local evidence completion}} \\
$\delta$ & Time window around an anchor image & 15 min \\
$n_{\mathrm{nb}}$ & Maximum additions per anchor image & 3 \\
$n_{\max}$ & Maximum additions per question & 6 \\
\midrule
\multicolumn{3}{l}{\textit{Bounded evidence consolidation}} \\
$K$ & Maximum size of the evidence set & 40 \\
$K_{\mathrm{ref}}$ & Protected referenced items, $\lfloor K/3 \rfloor$ & 13 \\
\midrule
\multicolumn{3}{l}{\textit{Answering from source media}} \\
$F_v$ & Maximum frames per video & 8 \\
$F$ & Maximum frames per question & 32 \\
-- & Long edge of images and frames & 256 px \\
-- & JPEG quality of images and frames & 88 \\
\bottomrule
\end{tabular}
\end{table}

\paragraph{Query-guided retrieval.} The Router reads each candidate as its text record. A media record lists the item ID, type, timestamp, location, a short caption, the caption, OCR text, and tags, and an email record lists the ID, timestamp, summary, and body. The Router returns its evidence notes $e_j$, gaps $g_j$, action, and the IDs of the items it cites, which form $\mathcal{R}_j$. The prompt asks it to cite not only the items that its evidence notes reference but also the items that establish when, where, or what the next retrieval depends on. The Router may take at most one reflect action in a row, and in round $T$ it is instructed to stop. In each round, the text ranking and the visual ranking are fused by weighted RRF,
\begin{equation}
s(i)=\frac{1}{\kappa+r_{\mathrm{t}}(i)}+\frac{w_v}{\kappa+r_{\mathrm{v}}(i)},
\label{eq:supp_rrf}
\end{equation}
where $r_{\mathrm{t}}(i)$ is the rank of item $i$ by text similarity to $q_j$, and $r_{\mathrm{v}}(i)$ is its rank by visual similarity. The second term is defined only for the at most $c_v$ highest-ranked images and videos whose visual similarity exceeds $\tau$, and is zero otherwise. Emails have no visual embedding and enter only through the text ranking.

\paragraph{Local evidence completion.} Completion follows \cref{eq:local_completion} of the main paper. For each anchor image, it keeps the at most $n_{\mathrm{nb}}=3$ images in the same city whose capture times lie within $\delta=15$ minutes of the anchor and that are not already in $\mathcal{B}$. The proposals of all anchors are merged, deduplicated, ordered by their smallest time difference to any anchor, and truncated to $n_{\max}=6$. The additions are appended after the retrieved candidates in the expanded pool $\mathcal{B}^{+}$, so they reach the Consolidator but do not alter the retrieval ranking or the Router state.

\paragraph{Bounded evidence consolidation.} The first $K_{\mathrm{ref}}=13$ referenced items form $\mathcal{R}^{*}$ and are placed at the beginning of the evidence set. The Consolidator receives $q$, the query sequence $Q$, the evidence notes $e_J$, the IDs in $\mathcal{R}^{*}$, and the text records of the remaining candidates in $\mathcal{B}^{+}$, and returns the IDs it keeps in a single call. Returned IDs that do not appear among the candidates are discarded, and the kept items follow $\mathcal{R}^{*}$, up to $K$ items in total.

\paragraph{Answering from source media.} The Answerer receives the question, the text records of all items in $\mathcal{E}$ in their evidence order, and then the source media of the images and videos in $\mathcal{E}$. Each image or group of video frames is preceded by a header of the form ``Evidence~$i$ (image id=\ldots{} [Location: \ldots, Timestamp: \ldots])'', which links the pixels to the record with the same index. Images and frames are resized to a long edge of 256 pixels and encoded as JPEG with quality 88. Videos contribute at most $F_v=8$ uniformly sampled frames each, and at most $F=32$ frames are passed per question.

\section{Evaluation and Cost Accounting}
\label{sec:supp_eval}

\paragraph{Scoring.} Each ATM-Bench question is scored according to its answer type. Number questions receive 1 if the normalized prediction exactly matches the ground truth and 0 otherwise. List questions receive the Jaccard index $|P\cap G|/|P\cup G|$ between the predicted list $P$ and the ground-truth list $G$, which penalizes both missing and extra items. Open-ended questions receive 1 if the judge accepts the prediction and 0 otherwise. We use the judge prompt of ATM-Bench unchanged (\cref{sec:supp_prompts}). The per-type scores in all tables are the means over the questions of each type, and QS is the mean score over all questions of each benchmark. All MultiHaystack questions are open-ended and are scored by the same judge.

\paragraph{Online cost.} The online cost of a method covers all API calls made after a question arrives. For EviLoom, these are the Router calls, the single Consolidator call, the Answerer call, and the text embeddings of the retrieval queries. For the baselines, these are their retrieval-time calls and the Answerer call. Each call is priced from the token counts reported by the API at the list price of its model, with cached tokens counted as part of the input and reasoning tokens as part of the output. Offline construction, such as building text records, indexes, or the memory structures of the baselines, is excluded for all methods, as are the judge calls. The query embeddings for visual retrieval are computed with a locally served Qwen3-VL-Embedding-8B and are not priced. \cref{fig:cost_accuracy} of the main paper reports the total online cost over each benchmark with GPT-5.6-Sol as the Answerer.

\section{Prompts}
\label{sec:supp_prompts}

We present the prompts of the Router, the Consolidator, and the Answerer, followed by the judge prompt used for evaluation. Placeholders are shown in braces and italics. In the Router prompt, the decision \texttt{"answer"} corresponds to the stop action in \cref{eq:router} of the main paper, and in the last round the decision rule is replaced by \texttt{Choose "answer" since this is the last allowed iteration.}

\begin{ttcolorbox}[Router]{Router System Prompt}
\texttt{You are a memory agent that plans how to gather evidence before producing a final response.}\\
\texttt{You are answering a question about a user's personal photo / video / email memories. Each "Memory snippet" is one indexed item rendered as ID, Type, Timestamp, Location, Short Caption, Caption, OCR, Tags (for media) or ID, Timestamp, Summary, Detail (for emails).}\\
\texttt{Always reply with a strict JSON object using this schema: \\
- evidence: JSON array of concise factual bullet strings derived ONLY from the retrieved snippets above. Preserve names, dates, IDs, places. Never mention missing or absent information here. \\
- gaps: missing specifics blocking a full answer; "None" if nothing is missing. \\
- decision: one of ["retrieve","answer","reflect"]. Choose "reflect" if you need to think; choose "answer" ONLY when evidence is solid and no gaps remain; choose "retrieve" otherwise. \\
- cited\_ids: JSON array of item ID strings (verbatim from the "ID: ..." field in any snippet shown above) that your evidence bullets directly reference or that are load-bearing reasoning pivots (temporal anchors, intermediate facts needed for the next hop). Include IDs of items that establish WHEN, WHERE, or WHAT that subsequent retrieval depends on. Empty array [] if no specific item is cited.}\\
\texttt{Conditional keys: \\
- retrieval\_query: only when decision == "retrieve". A STANDALONE search string, 5-15 tokens, *different from prior queries*. Reach for an anchor event/date/entity not yet found. \\
- detailed\_answer: only when decision == "answer"; a short answer grounded in the evidence. \\
- reasoning: only when decision == "reflect"; brief step-by-step thought.}\\
\texttt{Output ONLY the JSON object, no extra text.}
\end{ttcolorbox}

\begin{ttcolorbox}[Router]{Router User Prompt (Round $j$)}
\texttt{\# Question \\ \ph{question}}\\
\texttt{\# Evidence so far \\ \ph{evidence notes $e_{j-1}$}}\\
\texttt{\# Gaps \\ \ph{gaps $g_{j-1}$}}\\
\texttt{\# Memory snippets (this iteration's top-k) \\ \ph{text records of the candidates in $\mathcal{B}_j$}}\\
\texttt{\ph{temporal context, only when the question names an event that can be dated: the event, its time window and city, and the time range of the evidence retrieved so far}}\\
\texttt{\# Reasoning so far \\ \ph{latest reasoning from a reflect action}}\\
\texttt{\# Prior queries \\ \ph{queries issued so far}}\\
\texttt{\# Instructions \\
1. Update `evidence' with concise factual bullets drawn ONLY from the snippets / prior evidence. \\
2. Update `gaps'; set to "None" when nothing remains. \\
3. If you choose "retrieve", produce a query that is different from prior ones and targets the missing anchor. \\
4. Return ONLY the JSON object described above.}
\end{ttcolorbox}

\begin{ttcolorbox}[Consolidator]{Consolidator System Prompt}
\texttt{You are an evidence selector for a memory-QA agent. You will see a question, the reasoning trace (sub-queries issued in order), and a numbered list of candidate memory items (each item is one indexed image / video / email rendered as structured text). Your job is to select the items that should be passed to the final answerer (which sees raw pixels for selected media items).}\\
\texttt{Return ONLY a strict JSON object: \{"keep\_ids": ["$<$id1$>$", "$<$id2$>$", ...]\}}\\
\texttt{Rules: \\
- Pick at most `top\_k' items (you may pick fewer if the question is narrow and few items are relevant - quality over quantity). \\
- ALWAYS pick at least 1 item; even if no candidate is a clean match, pick the best partial match - the downstream answerer can still extract context. \\
- Rank primarily by relevance to the REASONING FRONTIER (the last sub-query in the trace) and the original question. An item need not match the original question - it may be a scaffolding anchor that the chain depends on. \\
- If the question asks to recall/list items (photos/emails/videos/days), prefer KEEPING more items so the answerer can enumerate. \\
- If the question asks for a single fact (number, name, date), prefer KEEPING only the items that directly support that fact, plus 1-2 contextual neighbors. \\
- IDs MUST be exact ID strings from the candidate list - never invent new IDs. \\
- Return ONLY the JSON object, no extra text.}
\end{ttcolorbox}

\begin{ttcolorbox}[Consolidator]{Consolidator User Prompt}
\texttt{\# Question \\ \ph{question $q$}}\\
\texttt{\# Reasoning trace (sub-queries in order - the LAST query is the frontier, rank by it) \\ \ph{query sequence $Q$}}\\
\texttt{\# Accumulated evidence bullets (from prior router iterations) \\ \ph{evidence notes $e_J$}}\\
\texttt{\# Already-pinned load-bearing items (NOT in the candidate list; already included in pool) \\ \ph{IDs in $\mathcal{R}^{*}$}}\\
\texttt{\# Candidate memory items (n=\ph{number of candidates}) \\ \ph{numbered text records of the candidates in $\mathcal{B}^{+}\setminus\mathcal{R}^{*}$}}\\
\texttt{\# Instruction \\
Select up to \ph{$K-|\mathcal{R}^{*}|$} candidate IDs whose raw media / content the final answerer should see. Prefer items relevant to the reasoning frontier and items that support multi-step reasoning chains. Output ONLY the JSON object \{"keep\_ids": [...]\}.}
\end{ttcolorbox}

\begin{ttcolorbox}[Answerer]{Answerer Prompt}
\textbf{System:}\\
\texttt{You are a QA assistant. Use ONLY the provided evidence to answer. If the evidence is insufficient, answer 'Unknown'. Respond with ONLY the answer - no preamble, no markdown, no step-by-step reasoning.}\\
\texttt{Match the answer to what the question asks: \\
- Media find/list questions (find/identify the PHOTOS, IMAGES, VIDEOS, or FILES themselves): respond with the matching evidence IDs ONLY, comma-separated, nothing else. \\
- Questions asking for a single VALUE - a DATE, TIME, DURATION, AMOUNT, COUNT, or price (when / how much / how many / how long): respond with ONLY that value in its natural form. Do NOT append a place, a second date, or any extra context to a value answer. \\
- Questions asking WHERE / WHICH place / WHAT thing / WHO / to describe or identify an entity: give a COMPLETE, specific answer. Include every identifying detail supported by the evidence - for a PLACE, name the specific venue/place AND its city or area (add region and country when the evidence provides them); include any distinguishing name or qualifier. Prefer a fuller, specific answer over a minimal one. NEVER add a detail that is not supported by the evidence (a wrong detail is worse than an omitted one).}\\
\textbf{User:}\\
\texttt{Question: \ph{question} \\
You will be given evidence items as images or video frames. Use only the evidence to answer, and reply with only the answer.}\\
\texttt{Evidence 1: \ph{text record of item 1} \\
... \\
Evidence $i$ (\ph{type} id=\ph{ID} [Location: \ph{location}, Timestamp: \ph{timestamp}]) \\
\ph{source image or sampled frames of item $i$} \\
...}
\end{ttcolorbox}

\begin{ttcolorbox}[Judge]{LLM Judgement Prompt}
\texttt{You are an evaluator, and you are given a task to evaluate a model predictions with a given question. Let's follow the instructions step by step to make a judgement.}\\
\texttt{1. As the first step, you need to check whether the prediction was really answering the question. \\
2. If the model prediction does provide a meaningful answer, judge whether the model Prediction matches the ground truth answer by reasoning according to the following steps: \\
2.1: Always assume the ground truth is correct. \\
2.2: Pay attention to theses special cases: \\
a. If the ground truth answer contains numbers, the value of "accuracy" is true only if numbers in ground truth and numbers in model predictions match very well; in case of math questions, "accuracy" is true only if the numbers in model predictions EXACTLY matches the numbers in ground truth; \\
b. If the ground truth answer contains time, and/or time range, "accuracy" is "true" only if if times and time ranges in ground truth and model predictions match very well. \\
c. If the ground truth answer contains a set of objects, "accuracy" is "true" if the model prediction covers most of the objects in the ground truth; however, "accuracy" if "false" if the model prediction has a lot of objects that are not in the ground truth. \\
d. If the ground truth is something similar to "I don't know", "accuracy" is "true" only if the model prediction also implies the similar thing. \\
2.3: Even if the prediction statement is reasonable, if it conflicts with or does not match the ground truth, "accuracy" should be "false". \\
2.4. "Accuracy" is true if the ground truth information is covered by the prediction. The prediction is allowed to provide more information but should not be against the ground truth. If it is hard to decide whether the prediction matches ground truth, "accuracy" should be "false".}\\
\texttt{Think step by step following the instructions above, and then make a judgment. Respond with only a single JSON blob with an "explanation" field that has your short(less than 100 word) reasoning steps and an "accuracy" field which is "true" or "false".}\\
\texttt{Question: \ph{question} \\
Ground truth: \ph{answer} \\
Prediction: \ph{prediction}}
\end{ttcolorbox}

\end{document}